\documentclass[journal]{IEEEtran}

\usepackage[T1]{fontenc}
\usepackage{amsmath,amssymb}
\usepackage{booktabs}
\usepackage{graphicx}
\usepackage{array}
\usepackage{makecell}
\usepackage{float}
\usepackage{url}
\usepackage{xcolor}

\title{COIN: Training-Free Remote-Sensing Mapping From a Few Labeled Regions via TabPFN In-Context Learning}
\author{Sha~Lu, Jixue~Liu, Lin~Liu, Jiuyong~Li, Kaylen~Smith, and Stefan~Peters
\thanks{All authors are with Adelaide University, Adelaide, SA 5000, Australia.}
\thanks{Corresponding author: Stefan Peters (e-mail: \texttt{stefan.peters@adelaide.edu.au}).}}

\begin{document}
\maketitle

\begin{abstract}
Dense labels for remote-sensing segmentation are expensive, and boundaries
such as smoke margins or ecotones are hard to label reliably, whereas an
analyst can quickly mark a limited number of regions with confidence. We
propose COIN, a training-free method that propagates such labeled regions to
a full map: it decomposes each scene into superpixels, describes every region
with a compact descriptor, and labels all remaining regions by in-context
prediction with a frozen tabular foundation model (TabPFN), using the labeled
regions as its context. On twelve hyperspectral smoke scenes, each mapped
from seed regions that an analyst drew in it, COIN reached a mean smoke F1 of
0.71, against at most 0.63 for random forests, gradient-boosted trees and
nearest-neighbor classifiers trained on the same seeds, and had the highest
F1 in ten of the twelve scenes. A multispectral vegetation benchmark of six
sites, on which region labels were simulated from dense reference masks,
allowed a controlled study of the labeling budget and of COIN's design: with
1000 labeled regions per site COIN reached a present-class mean intersection
over union (mIoU) of 0.71 on test tiles from separate spatial blocks, against
at most 0.67 for the same classifiers, and it was the most accurate method in
every site with 250 or 1000 regions; tree ensembles given up to 44 times more
regions did not close the gap on average. Ablations showed that the region
descriptor, above all the near-infrared band, mattered more than how the
context was built.
\end{abstract}


\section{Introduction}
\label{sec:intro}

Dense semantic maps underpin many remote-sensing applications, from
vegetation and biodiversity monitoring to environmental assessment and
disaster response. They are typically produced either by analysts who
delineate classes directly on the imagery or by segmentation networks
trained on previously labeled scenes
\cite{chen2018deeplab,zhou2018unetplusplus,wang2021loveda}. Both routes are
expensive, for different reasons. Drawing every class boundary by hand is
slow, so it is practical
only for small areas \cite{bearman2016whats,lin2016scribblesup}. A network
avoids this for the area it maps, but it first needs a representative labeled
training set, and it must be retrained for each new sensor, study area or
class schema, and often again when the acquisition conditions or the
processing of the same sensor's data change
\cite{tuia2016domain,tuia2016multisource}. Such training sets are often
unavailable precisely when a new map is needed.

Exhaustive labels are not only expensive but often unreliable. Many classes of
interest have no sharp boundary in the imagery: the edge of a smoke plume
fades into haze \cite{yao2026hyperspectralsmoke}, ecological communities
grade into one another \cite{foody1996fuzzy}, and mixed pixels are common at
medium resolution \cite{fisher1997pixel}. Analysts asked to delineate such
boundaries disagree, and the resulting labels are noisy exactly where they are
hardest to produce \cite{powell2004sources,northcutt2021confident}. What an
analyst can label reliably is far less: a limited number of regions per class
in places where the class is unambiguous, for example the core of a plume,
open water or the interior of a stand. The practical question is therefore
how far a small set of confidently labeled regions can be propagated into a
dense map \emph{without} training a task-specific segmentation network.

We address \emph{within-scene region propagation}: an analyst who needs a
map of one image or area labels a few regions of each class across that
scene, and every other region is labeled from them. This matches how maps are
often made in practice, for example when delineating the smoke of one fire
event or mapping the vegetation of one survey area, where no labeled archive
for the sensor, classes and conditions exists. Because the labeled regions
are spread over the scene, they represent its classes and acquisition
conditions, so the task is to propagate labels within the scene, not to
generalize to unseen scenes. The setting itself is long
established: it is that of conventional supervised classification, in which
an analyst digitizes training areas in the scene to be classified
\cite{lu2007survey}, and of hyperspectral image classification from a few
labeled pixels \cite{campsvalls2007semi}; more recent work trains
segmentation networks from sparse point or scribble annotations
\cite{hua2021sparse}. COIN keeps this setting and, as object-based
image analysis does \cite{blaschke2010object}, labels and predicts regions
rather than pixels, but it trains no model.

Existing options cover this setting only partially. Classical classifiers
such as nearest neighbors \cite{cover1967nearest} and random forests
\cite{breiman2001random} can be fitted to a few labeled regions but tend to
degrade when examples are scarce. Supervised segmentation networks are
accurate when dense labels are abundant, but they need pixel-level masks and
retraining, and their accuracy and stability drop when training data are
limited. Vision foundation models and open-vocabulary segmenters
\cite{caron2021emerging,oquab2024dinov2,radford2021learning,kirillov2023segment,li2024segearthov}
are pretrained on RGB imagery and define classes through text or visual
prompts, which does not directly accommodate analyst-defined classes in
multispectral data.

Tabular foundation models offer a different route. TabPFN (Tabular
Prior-data Fitted Network)
\cite{muller2022transformers,hollmann2023tabpfn,hollmann2025accurate} is a
foundation model for tabular data. It has been pretrained on a very large
number of synthetic datasets, generated from a wide range of simulated
relationships between features and targets, and has thereby learned general
knowledge of how to predict from few examples. Given a small table of labeled
examples, it predicts the labels of new examples directly, without being
trained on the new task, and this learned prior is what allows it to work
with few labels. These properties
match the setting above. In a broad benchmark of small tabular datasets
from many domains, TabPFN was more accurate than established tabular
methods \cite{hollmann2025accurate}. It needs no training or hyperparameter tuning for a new scene,
for which an analyst would have no validation data. It accepts any numerical
features, so it can use whatever spectral bands and indices a sensor
provides. Images, however, are not tables.

This paper proposes COIN (COnfident-region IN-context
mapping), a method that bridges this gap. COIN divides each image into
superpixel regions, describes every region by a row of features
suited to the application, and gives a frozen TabPFN the analyst's labeled
regions as its \emph{context}, from which every other region is labeled.

We evaluate COIN in two complementary ways. Twelve hyperspectral smoke
scenes, each with seed regions drawn by an analyst, test it in exactly the
setting it is designed for. A multispectral vegetation benchmark with dense
reference masks, from which region labels are simulated, allows a controlled
study of the labeling budget and of COIN's design choices. Without training
any model, COIN raised the mean smoke F1 from at most $0.63$ to $0.71$, with
the highest F1 in ten of the twelve scenes, and it was the most accurate
method in every vegetation site with 250 or 1000 labeled regions, raising the
mean intersection over union (mIoU) from at most $0.67$ to $0.71$. Even tree ensembles given up to 44
times more labeled regions did not close the gap on average.

Our contributions are as follows.
\begin{itemize}
	\item \textbf{Method.} We propose COIN, which casts within-scene mapping
	from a few labeled regions as training-free, region-level in-context
	inference: a frozen TabPFN labels every superpixel region of
	a scene from the labeled regions, each described by one row of
	exchangeable features.
	\item \textbf{Validation under real conditions.} For wildfire smoke
	detection, using the seed regions an analyst actually drew in twelve
	hyperspectral scenes, we show that COIN maps smoke more accurately than
	classifiers trained on the same seeds, consistently across scenes and
	without training any model.
	\item \textbf{Analysis under controlled conditions.} For vegetation
	community mapping in support of biodiversity monitoring, in a controlled
	study with simulated labels, we show that COIN is the most accurate method
	in every site even when labels cover less than 2\% of the site's regions,
	and that the strongest baselines, random forest and gradient-boosted
	trees, do not close the gap on average even when given up to 44 times
	more labeled regions. Ablations show that the region descriptor, more
	than how the context is built, determines COIN's accuracy, and that
	features of a vision foundation model appended to the descriptor can
	raise it further.
\end{itemize}

The remainder of the paper is organized as follows.
Section~\ref{sec:related} reviews related work, and Section~\ref{sec:method}
formulates the problem and describes COIN\@. Section~\ref{sec:experiments}
evaluates COIN on wildfire smoke mapping with analyst labels and in a
controlled study of vegetation mapping.
Section~\ref{sec:discussion} discusses the results and limitations, and
Section~\ref{sec:conclusion} concludes.

\section{Related Work}
\label{sec:related}

\subsection{Mapping From Analyst-Labeled Samples}
Conventional supervised classification of remote-sensing imagery starts from
training areas that an analyst digitizes in the scene to be classified; a
classifier is fitted to them and applied to the rest of the scene
\cite{lu2007survey}. Nonparametric classifiers such as nearest neighbors
\cite{cover1967nearest}, random forests \cite{breiman2001random,belgiu2016random}
and gradient-boosted trees \cite{friedman2001greedy,ke2017lightgbm} are
common choices, and they serve as our baselines. In hyperspectral image
classification, where labeled pixels are especially scarce, semi-supervised
methods propagate a few labels through the structure of the unlabeled data
\cite{campsvalls2007semi}. Object-based image analysis moved the unit of
classification from pixels to image objects, segments described by spectral,
textural and geometric attributes \cite{blaschke2010object}, and superpixel
algorithms such as SLIC produce such segments efficiently
\cite{achanta2012slic,stutz2018superpixel}. COIN keeps this setting and its
region unit, but replaces the fitted classifier with in-context prediction by
a frozen pretrained model, so nothing is trained or tuned for a scene.

\subsection{Sparse and Weak Supervision}
Sparse and weak supervision reduce the annotation needed to train
segmentation networks. Points and scribbles are much faster to draw than
dense masks \cite{bearman2016whats}, and ScribbleSup jointly propagates
scribble labels and learns the network parameters \cite{lin2016scribblesup}.
In remote sensing, FESTA trains networks from incomplete scribbled
annotations with feature and spatial neighborhood regularization
\cite{hua2021sparse}, and Li et al.\ train scribble-supervised target
extraction with deformation consistency and an active-contour loss
\cite{li2023scribbleconstraint}. Like COIN, these methods start from labels
that cover only part of the image, but they train a network for each task;
COIN instead uses the labeled regions of a scene directly as the context of a
frozen predictor.

\subsection{Foundation-Model and In-Context Segmentation}
Vision foundation models offer pretrained features and promptable
segmentation. DINOv2 learns general-purpose visual features by
self-supervision \cite{oquab2024dinov2}, and SAM segments objects from point
or box prompts without assigning them classes \cite{kirillov2023segment}.
Open-vocabulary segmenters define classes through language: SegEarth-OV
adapts CLIP \cite{radford2021learning} to remote-sensing images without
training on segmentation labels \cite{li2024segearthov}. Few-shot and
in-context segmentation instead specify the task through annotated examples:
PANet matches query pixels to class prototypes built from support images
\cite{wang2019panet}, and Painter and SegGPT take example image--mask pairs as
a visual prompt \cite{wang2023images,wang2023seggpt}. These models are
pretrained on RGB imagery, and their classes come from text or from examples
encoded by a visual backbone, which does not directly accommodate
multispectral bands or classes that differ mainly in their spectra. In our
ablation, frozen DINOv2 features of the true-color image were less accurate
than COIN's descriptor, although appending them to it raised accuracy
(Section~\ref{sec:results-context}). COIN shares the example-conditioned
interface but represents the examples as rows of features that any sensor
can provide.

\subsection{Tabular Foundation Models and Their Context}
Prior-data fitted networks (PFNs) learn, from tasks sampled from a prior, to
approximate posterior prediction for a new labeled dataset
\cite{muller2022transformers}. TabPFN applies this principle to small tabular
classification problems without parameter updates \cite{hollmann2023tabpfn},
and TabPFN v2 extends it to broader classification and regression settings
\cite{hollmann2025accurate}. Applications beyond conventional tables show that
the representation is the key step: the original PFN study includes few-shot
image classification \cite{muller2022transformers}, and TabPFN-TS casts
forecasting as tabular regression over temporal features \cite{hoo2025tables}.
COIN casts dense mapping in the same way, with superpixel regions as rows and
region predictions expanded back to the pixels. Because every prediction
attends to the whole context, the context size is bounded, and which labeled
examples to keep becomes a choice. LUCoS selects examples before they are
labeled, as medoids in the embedding of the TabClustPFN clustering encoder
\cite{ipas2026lucos,zhao2026tabclustpfn}. In COIN the regions are already
labeled, so the context is allocated by class quotas and filled by uniform
sampling within each class; in our ablation, medoid selection within the
quotas, in descriptor space or in the TabClustPFN embedding, did not
consistently improve on uniform sampling (Section~\ref{sec:results-context}).

COIN thus keeps the analyst-defined training areas and the region unit of
conventional remote-sensing classification, and replaces the fitted
classifier with in-context prediction by a frozen tabular foundation model.

\section{Methodology}
\label{sec:method}

\subsection{Problem Formulation}
\label{sec:method-problem}
Let $I$ be the image to be mapped: a single scene, or the tiles of one
acquisition. COIN partitions $I$ into a set of regions $\mathcal{R}$. An
analyst labels a small subset $\mathcal{L}\subset\mathcal{R}$ by drawing
polygons over areas they are confident about; each labeled region $r$ has a
class $y_r\in\{1,\ldots,C\}$. Every region is described by a feature vector
$x_r\in\mathbb{R}^{d}$. The task is to assign a class to every unlabeled
region $r\in\mathcal{R}\setminus\mathcal{L}$, and thereby to every pixel of
$I$, using only the labeled regions of the same image and without training
or fine-tuning any model.

\begin{figure*}[!t]
	\centering
	\includegraphics[width=\textwidth]{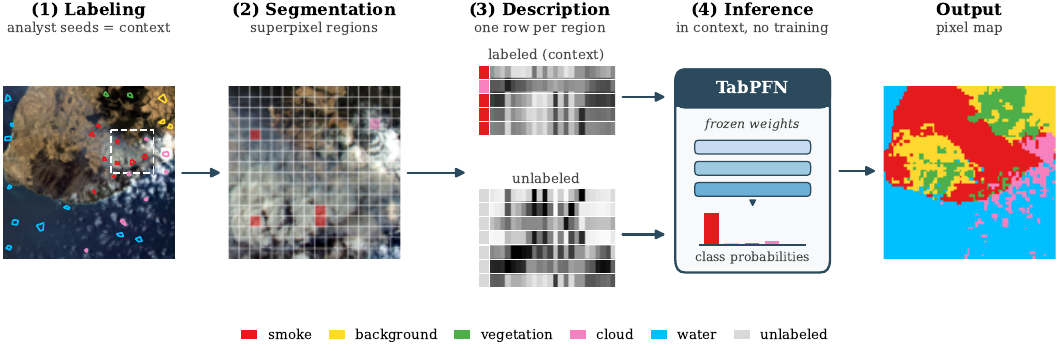}
	\caption{The COIN framework, illustrated on a hyperspectral smoke
		scene. (1) Labeling: the analyst outlines a few areas of confident class
		(colored outlines); the regions they cover form TabPFN's context.
		(2) Segmentation: the image is divided into superpixels,
		shown for the area in the dashed box, with labeled regions filled by
		class. (3) Description: every region becomes one row of features.
		(4) Inference: a frozen TabPFN predicts the class of every unlabeled
		row, using the labeled rows as its context. Output: the predicted classes assigned to
		the pixels of each region.}
	\label{fig:framework}
\end{figure*}

As shown in Fig.~\ref{fig:framework}, mapping with COIN takes four steps,
of which only the first involves the analyst. (1)~\emph{Analyst labeling}:
the analyst marks a few areas whose class they are confident about; the
regions these areas cover become the labeled regions and serve directly as
TabPFN's context (Section~\ref{sec:method-labels}). (2)~\emph{Superpixel segmentation}
divides the image into regions
(Section~\ref{sec:method-regions}). (3)~\emph{Region description}
represents every region, labeled or not, by one row of numerical features,
turning the image into a table (Section~\ref{sec:method-features}).
(4)~\emph{In-context inference} lets a frozen TabPFN predict the class of
every unlabeled row, using the labeled rows as its context
(Section~\ref{sec:method-inference}). Steps 2--4 are automatic, and each has
a fixed interface, so the same pipeline applies to different sensors and
applications; only the region features may be adapted to the task.

\subsection{Analyst Labeling}
\label{sec:method-labels}
The first module supplies the only human input to COIN: the image to be
mapped and a few polygons of known class drawn on it. Its output, a set of
class-labeled polygons, becomes the labeled regions once the image is
segmented in the next module.
The analyst labels only areas whose class they are sure of, typically small
polygons inside homogeneous parts of each class that occurs in the image.
This includes classes that are not of interest in themselves, such as cloud
or water when mapping smoke, so that the context also shows what the target
class is not. No boundary has to be delineated and no class has to be
labeled exhaustively. Once the image is divided into regions
(Section~\ref{sec:method-regions}), a region receives class $c$ if a fraction of
at least $\tau$ of its pixels falls inside polygons of class $c$ and none
falls inside polygons of another class ($\tau=0.5$ for the smoke scenes;
the simulated labels of the vegetation study are described in
Section~\ref{sec:design-budget});
other regions, including those that straddle the polygons of two classes,
remain unlabeled. The labeled regions are not used to train a model: after
regions without enough image data are dropped
(Section~\ref{sec:method-inference}), they form TabPFN's
context directly.

\subsection{Superpixel Segmentation}
\label{sec:method-regions}
The second module divides the image into the regions that all later steps
work on. It takes the image and returns a region map, to which the
analyst's polygons from the first module are transferred to give the labeled
regions.
COIN labels and predicts regions rather than pixels. A region is a group of
adjacent pixels with similar spectra, so that one class can stand for all of
them; COIN obtains the regions by over-segmenting the image into
superpixels, and we use the terms region and superpixel interchangeably.
Working with regions has three advantages. An analyst's polygon covers
several whole regions, so a few polygons yield enough labeled rows. Region
statistics are less noisy than single pixels. And the image becomes a table
of thousands of rows rather than millions of pixels. The segmentation has to
balance two requirements: regions must be small enough not to straddle class
boundaries, since each receives a single class, yet large enough to carry
stable statistics. Any over-segmentation method that meets them can be used.
We use simple linear iterative clustering (SLIC)
\cite{achanta2012slic}, which produces compact regions of
controllable size, and run it on the spectral bands of the sensor rather than
on a true-color rendering; the settings are given in
Section~\ref{sec:design-impl}.

\subsection{Region Description}
\label{sec:method-features}
The third module turns each region from the second module into one row of
numerical features, so that the image becomes a table with one row per
region: the rows of labeled regions carry a class, the others do not. This
table is the input of the last module.
TabPFN only requires that every region be described by a fixed-length row of
numbers, so the descriptor is an exchangeable module of COIN\@. By default,
COIN uses a generic descriptor that summarizes each region by four groups of
features: spectral statistics of the bands and of common spectral indices,
texture and internal heterogeneity, shape and position, and contrast with
its surroundings. The descriptor is computed from the blue, green, red and
near-infrared (NIR) bands; for hyperspectral imagery, from composites that
average all bands within these wavelength windows, extended by label-free
principal components of the scene so that the remaining spectral
information is kept. COIN uses this descriptor unchanged in all experiments
except the ablations that vary it (Section~\ref{sec:results-context}).
The generic descriptor is a default, not a requirement. When domain
knowledge suggests features that separate the classes of interest better,
such as burn-severity or smoke indices, or when features of a vision
foundation model are available, they can replace or extend it without
changing any other module, and may improve the maps; whether they
do should be checked on the labeled regions.

\subsection{In-Context Inference}
\label{sec:method-inference}
\label{sec:method-alloc}
The last module predicts the class of every unlabeled row of the table,
using the labeled rows as TabPFN's context $\mathcal{S}$, and maps the
predictions back to the pixels of the image. It first builds the context
from the labeled rows and then runs the inference.

\emph{Context construction.} The context is built in three steps. First, labeled
regions that lie largely outside the image data, such as at the image edge,
are dropped, because their descriptor is computed from too few pixels. Second, the size of the context is checked. TabPFN does not
learn a compact model from the context; instead, every prediction attends to
all context rows. Its memory and run time therefore grow with the number of
rows, and it was pretrained on small tables, so the context is capped at $K$
rows. When the labeled
regions fit within the cap, as is usual when an analyst labels a scene by
hand, all of them form the context. If the labeled regions exceed the cap,
a subset of $K$ regions is selected as the context. This selection can
matter because the class frequencies in the context act as
an implicit prior on TabPFN's predictions. TabPFN approximates the Bayesian
posterior predictive distribution given its context \cite{muller2022transformers},
in which class frequencies enter as the class prior; a classifier's outputs
depend on the class priors of its training data \cite{saerens2002adjusting}, and
in-context learners in particular are biased toward the labels that are frequent
in their context \cite{zhao2021calibrate}.

To control this prior, COIN sets how many of the $K$ context regions each
class contributes, assigning class $c$ the quota
\begin{equation}
	q_c \propto n_c^{\alpha}, \qquad \sum_c q_c = K,
	\qquad 0 \le \alpha \le 1,
	\label{eq:alloc}
\end{equation}
where $n_c$ is the number of labeled regions of class $c$; within each
class, COIN samples uniformly. Natural allocation ($\alpha=1$) preserves the
class proportions but can leave rare classes with few examples; equal
allocation ($\alpha=0$) covers rare classes well but inflates their apparent
prevalence. COIN uses square-root allocation ($\alpha=0.5$) as a compromise
(the three allocations are compared in Section~\ref{sec:results-context}).

Third, the features are standardized, because they have very different units
and ranges (reflectances, index values, region areas and positions). Each
feature is shifted and scaled by its mean and standard deviation over the
context alone, giving the standardized context $\mathcal{S}^*$, and the same
transformation is applied to every unlabeled region, so that labeled and
unlabeled rows share one scale that depends only on the labeled regions.

\emph{Inference.} Given $\mathcal{S}^*$ and the standardized descriptor $x_r$
of an unlabeled region, a frozen TabPFN classifier estimates
\begin{equation}
	\hat{p}(y \mid x_r, \mathcal{S}^*)
\end{equation}
in a single forward pass, and the predicted class
$\hat{y}_r=\arg\max_y \hat{p}(y \mid x_r,\mathcal{S}^*)$ is assigned to all
pixels of region $r$. No parameter of TabPFN is updated: changing the
labeled regions, the classes or the sensor only changes the table that
TabPFN reads. COIN therefore maps a new scene from a few labeled regions without
training or tuning a model.

\section{Experiments}
\label{sec:experiments}

The experiments evaluate COIN through three research questions:
\begin{itemize}
	\item \textbf{RQ1:} How accurately does COIN map a scene from the seed
	regions that an analyst drew in it, relative to baseline methods trained on
	the same regions?
	\item \textbf{RQ2:} How does COIN's accuracy, relative to the baselines,
	change with the number of labeled regions?
	\item \textbf{RQ3:} How much does each design choice of COIN, such as the
	class quotas, the selection within classes and the region descriptor, contribute to
	its accuracy?
\end{itemize}
We address them in two complementary settings. The first is the setting
COIN is designed for: wildfire smoke mapping in hyperspectral scenes, each
labeled by an analyst who drew a few seed polygons in it
(Section~\ref{sec:yam6}). It answers RQ1 with real labels, but the labels
cannot be varied, because each scene has exactly the seeds that were drawn in it.
The second is therefore a controlled study of vegetation mapping in
multispectral imagery with dense reference masks, from which labeled regions
are simulated (Section~\ref{sec:design}), so that the labeling budget and the
construction of the context can be varied systematically; it answers
RQ2 and RQ3. Section~\ref{sec:design-impl} first gives the setup common to
both settings; each of the following subsections then describes its
data and protocol and reports its results, and
Section~\ref{sec:results-cost} compares computational cost.

\subsection{Common Experimental Setup}
\label{sec:design-impl}

Both settings use the same implementation of COIN, with every setting fixed
before evaluation. We describe it in the order of the modules in
Section~\ref{sec:method}.

\emph{Superpixel segmentation.} SLIC is run on tiles of $256\times256$
pixels, with 64 regions per tile, compactness 8.0 and Gaussian smoothing
$\sigma=1.0$; tiling only bounds region size and memory. Its input is a
feature image of the blue, green, red and NIR bands together with NDVI and
the normalized difference water index (NDWI), each normalized per tile to its
1st--99th percentile range. For the hyperspectral scenes, the four bands are
composites that average all bands within the 450--520, 520--600, 630--690 and
760--900~nm windows.

\emph{Region description.} Every region is described by the 64 features of
Table~\ref{tab:descriptor}, computed from the four bands and four spectral
indices. For the hyperspectral scenes, the region means of the first 16
principal components of the scene, fitted to all valid pixels without labels,
are appended (80 features). The descriptor is kept compact so that the
context remains a small table, the regime in which TabPFN was pretrained.

\begin{table}[!t]
	\centering
	\caption{Generic region descriptor (64 features), grouped as in
		Section~\ref{sec:method-features}. Bands: blue, green, red, NIR;
		indices: NDVI, green NDVI, NDWI, red/green ratio.}
	\label{tab:descriptor}
	\scriptsize
	\begin{tabular}{@{}p{0.2\columnwidth}p{0.62\columnwidth}r@{}}
		\toprule
		Group & Features & Dim. \\
		\midrule
		Spectral statistics & Mean and standard deviation of each band and
		index; 10th, 25th, 50th, 75th and 90th percentiles of each band; 10th,
		50th and 90th percentiles of each index & 48 \\
		Texture & $3\times3$ local standard deviation and gradient magnitude of
		NIR and NDVI; mean within-region band variance & 5 \\
		Shape and position & Normalized centroid (2), bounding-box aspect ratio,
		fill ratio, area, valid-pixel fraction & 6 \\
		Contrast & Region mean minus tile mean of each band and of NDVI & 5 \\
		\bottomrule
	\end{tabular}
\end{table}

\emph{Context construction and inference.} Labeled regions with more than
5\% of pixels without image data, or smaller than 25 pixels, are dropped; in
Biodiversity this removed 0.16\% of the candidate regions, all for missing
image data. The context cap is $K=1000$. When the cap applies,
class quotas (\ref{eq:alloc}) are rounded with the largest-remainder method,
so that every class receives at least one region and no class more than it
has. Inference uses the TabPFN v2.6 classifier checkpoint (package 7.1.1)
with \texttt{n\_estimators=1} and \texttt{ignore\_pretraining\_limits=True},
on one NVIDIA RTX 6000 Ada Generation GPU.

\emph{Baselines.} We compare COIN with classifiers that are trained on the
labeled regions and take exactly the same features as input, so that any
difference in accuracy comes from the predictor rather than from the
representation. Random forests (RF) \cite{breiman2001random} and
gradient-boosted trees (GBT) \cite{friedman2001greedy,ke2017lightgbm} are
strong classifiers for tabular features and are widely used in
remote-sensing classification \cite{belgiu2016random}; the 1- and
5-nearest-neighbor classifiers (1-NN, 5-NN) \cite{cover1967nearest}
propagate the labels of the most similar labeled regions, the simplest form
of label propagation from seeds. The nearest-neighbor classifiers use
features standardized with the labeled regions' statistics; RF has 500
trees, and GBT is a histogram implementation with 500 iterations, learning
rate 0.05, 63 leaves and early stopping on a 10\% split of the labeled
regions (on the smoke scenes, where a class may have a single labeled
region, a fixed 200 iterations instead); both ensembles use balanced class
weights. All hyperparameters are
fixed in advance and never tuned on evaluation data.

\subsection{Wildfire Smoke Mapping With Analyst Labels}
\label{sec:yam6}

This subsection tests COIN with labels that analysts actually drew, on
the YAM6 hyperspectral dataset.

\subsubsection{YAM6 Data}

The YAM6 dataset consists of twelve hyperspectral scenes acquired by YAM-6, a
satellite operated by Loft Orbital that carries the Chameleon push-broom
hyperspectral imager (Dragonfly Aerospace), in a sun-synchronous orbit at
about 470~km. The scenes were collected and labeled within our project on
onboard wildfire smoke detection \cite{lu2026wise}. The ground sampling
distance is about 10~m, and each scene of $2048\times2048$ pixels covers
roughly 18--21~km on each side, with 92--95 usable reflectance bands between
470 and 891~nm. The scenes include sites in Australia, the United States,
India, Japan, the United Kingdom and Montenegro.

\subsubsection{Labels}

Because the labels provide both the input and the reference of the
evaluation, they were drawn against independent evidence of fire and smoke
by the authors, acting as analysts. For each scene, the analysts located the active fires with VIIRS active-fire
detections \cite{schroeder2014viirs}, from Digital Earth Australia Hotspots
for the Australian scenes and NASA FIRMS elsewhere, and compared the YAM-6
image with PlanetScope imagery (nearly all land imaged daily at about 3~m),
viewed in Planet Explorer on the days before, of and after the
acquisition to confirm that the fire was active and to follow its smoke; for the Australian scenes, fire-agency incident reports
and burn-severity maps of the preceding week were also consulted. The
hotspots locate the fire but not the smoke, because they are detected at a
different time and the plume drifts downwind, so the smoke itself was
delineated in the YAM-6 image. Smoke was distinguished from cloud by comparing the
blue and near-infrared bands: smoke particles scatter blue strongly but are
nearly transparent in the near infrared, where the ground remains visible
through them, whereas cloud is opaque in every band.

The labels were drawn in LabelMe on true-color renderings at full
resolution, as two kinds of polygons that serve different purposes.
\emph{Seed polygons} are the
input to every method: they mark small areas the analysts were confident about,
for five classes (smoke, background, vegetation, cloud, water; not every class
occurs in every scene). They are exactly the confident region labels that
COIN is designed for, and they are the only labels any method sees.
\emph{Extent polygons} are used only for evaluation: they outline all smoke
the analysts could see, and the smoke maps of all methods are scored against
them, so they measure how well each map agrees with the analysts' visual
delineation of the smoke. The analysts considered the extents complete for
visible smoke but uncertain for faint haze, which may also be delineated
inconsistently between scenes.

\begin{figure*}[!t]
	\centering
	\includegraphics[width=0.92\textwidth]{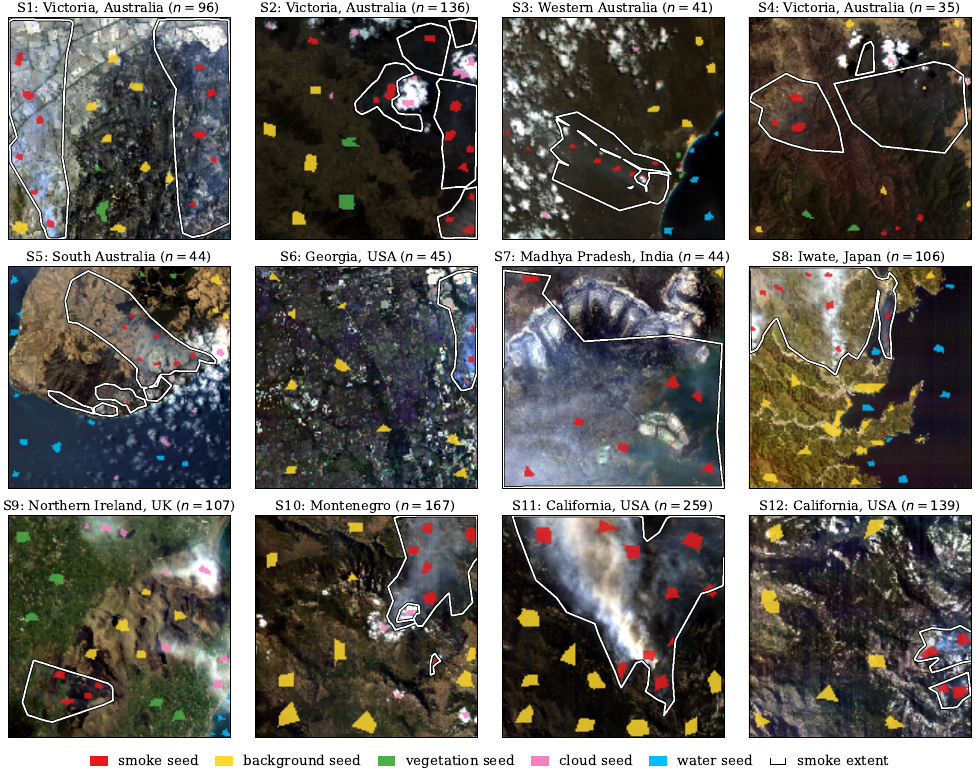}
	\caption{The twelve YAM6 scenes in true color, numbered as in
		Table~\ref{tab:yam6}, with the seed polygons (filled by class),
		the only labels used by any method, and smoke extent polygons (white
		outline), used only for evaluation. $n$: labeled regions obtained from
		the seed polygons.}
	\label{fig:yam6-overview}
\end{figure*}

Seed polygons are transferred to the superpixel regions as described in
Section~\ref{sec:method-labels}: a region takes the class of a seed polygon
if at least half of its pixels lie inside polygons of that class and none
lies inside polygons of another class ($\tau=0.5$); all other regions remain
unlabeled.
This rule yields between 35 and 259 labeled
regions per scene, well below the context cap of $K=1000$. All labeled regions of a scene
therefore form COIN's context.
Fig.~\ref{fig:yam6-overview} shows all twelve scenes with their seed
polygons and smoke extents.

\subsubsection{RQ1: How Accurately Does COIN Map a Scene From an Analyst's Seed Regions, Relative to Baselines Trained on the Same Regions?}

In each scene, COIN and the baselines described in Section~\ref{sec:design-impl}
receive the same labeled regions and predict every other region.
Smoke F1 is computed over pixels, excluding seed
pixels and a band of $w$ pixels on either side of each extent boundary, which
removes the least reliable part of the reference. We report $w=5$; with $w=0$
or $w=15$ instead, the mean F1 of every method changes by less than $0.01$,
and COIN remains the most accurate on average.

Table~\ref{tab:yam6} reports smoke F1 for each of the twelve scenes. COIN
reaches a mean F1 of $0.707$, against $0.624$ for RF, $0.574$ for GBT, and
$0.634$ and $0.608$ for 1-NN and 5-NN\@. It has the higher F1 in 11 or 12 of
the twelve scenes against every baseline, and the advantage is consistent
across scenes (paired Wilcoxon signed-rank test, $p\le 0.005$ against every
baseline).

COIN is not the most accurate method in two scenes, both among the most
difficult. In one (S12), where the smoke is thin, every method marks smoke
well outside the smoke extent, and COIN ($0.500$) is less accurate than
RF ($0.525$) and 5-NN ($0.537$); in the other (S9), GBT is slightly more
accurate ($0.481$ against $0.462$).

\begin{table}[!t]
	\centering
	\caption{Smoke F1 per YAM6 scene with real analyst seed labels (boundary
		band $w=5$). $n$: labeled regions of the scene, used by every method.
		Best value per scene in bold. Wins: scenes in which COIN has a higher
		F1 than the baseline. $p$: two-sided paired Wilcoxon signed-rank test of
		COIN against the baseline over the twelve scenes (exact). S11 and S12 show the same fire on 1 and 6 October
		2026.}
	\label{tab:yam6}
	\scriptsize
	\setlength{\tabcolsep}{3pt}
	\begin{tabular}{@{}llrccccc@{}}
		\toprule
		Scene & Location & $n$ & COIN & RF & GBT & 1-NN & 5-NN \\
		\midrule
		S1 & Victoria, Australia & 96 & \textbf{0.846} & 0.751 & 0.744 & 0.744 & 0.734 \\
		S2 & Victoria, Australia & 136 & \textbf{0.646} & 0.625 & 0.610 & 0.599 & 0.623 \\
		S3 & Western Australia & 41 & \textbf{0.420} & 0.362 & 0.416 & 0.397 & 0.297 \\
		S4 & Victoria, Australia & 35 & \textbf{0.669} & 0.573 & 0.000 & 0.492 & 0.504 \\
		S5 & South Australia & 44 & \textbf{0.670} & 0.611 & 0.546 & 0.653 & 0.604 \\
		S6 & Georgia, USA & 45 & \textbf{0.739} & 0.450 & 0.446 & 0.550 & 0.394 \\
		S7 & Madhya Pradesh, India & 44 & \textbf{0.867} & 0.846 & 0.849 & 0.861 & 0.850 \\
		S8 & Iwate, Japan & 106 & \textbf{0.812} & 0.508 & 0.587 & 0.673 & 0.601 \\
		S9 & Northern Ireland, UK & 107 & 0.462 & 0.456 & \textbf{0.481} & 0.390 & 0.371 \\
		S10 & Montenegro & 167 & \textbf{0.902} & 0.832 & 0.898 & 0.829 & 0.841 \\
		S11 & California, USA & 259 & \textbf{0.949} & 0.947 & 0.931 & 0.934 & 0.941 \\
		S12 & California, USA & 139 & 0.500 & 0.525 & 0.383 & 0.486 & \textbf{0.537} \\
		\midrule
		Mean & & & \textbf{0.707} & 0.624 & 0.574 & 0.634 & 0.608 \\
		Wins & & & & 11 & 11 & 12 & 11 \\
		$p$ & & & & 0.005 & 0.005 & 0.0005 & 0.003 \\
		\bottomrule
	\end{tabular}
\end{table}

Table~\ref{tab:yam6} also shows that accuracy depends more on the scene
than on the method. In S7 and S11 every
method reaches an F1 above $0.84$, whereas in S3, S9 and S12 no method
exceeds $0.54$. Because of this spread, the mean F1 alone says little, and
the methods are compared scene by scene, through the wins and the paired
test in Table~\ref{tab:yam6}. The choice of method matters most when a scene
has very few labeled regions: S4 has only 35, including a single cloud
region, and GBT predicts no smoke at all (F1 $=0$), whereas COIN reaches
$0.669$.

\begin{figure*}[!t]
	\centering
	\includegraphics[width=\textwidth]{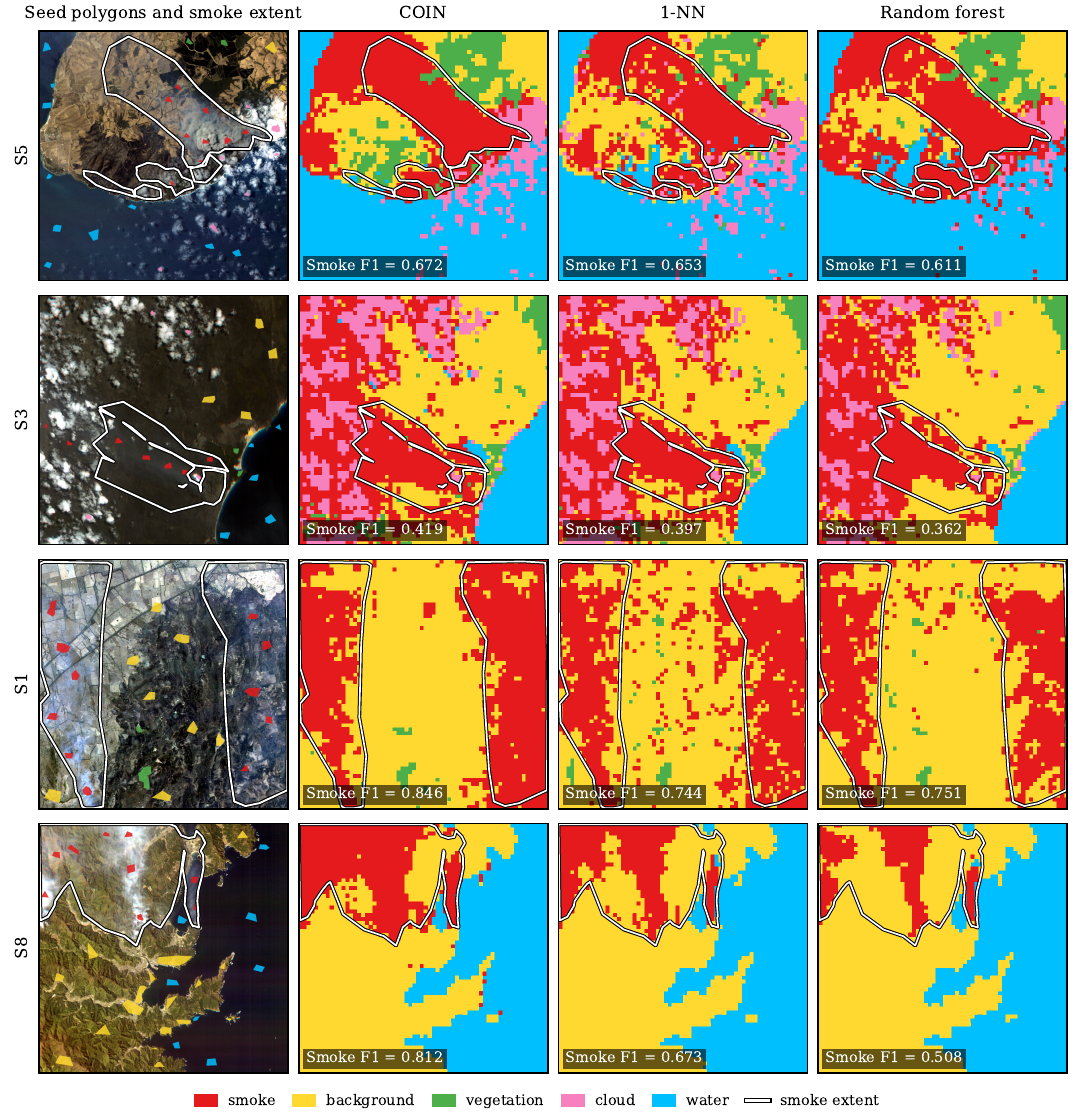}
	\caption{Multi-class maps from analyst seeds on four YAM6 wildfire scenes. Left to right: seed polygons
		(filled), the only labels used, with the smoke extent (white outline),
		used only for scoring; COIN, 1-NN and random-forest maps of the seeded
		classes with the extent outlined. Rows are numbered as in
		Table~\ref{tab:yam6}. Only smoke is evaluated quantitatively, because the
		reference contains no extents for the other classes. Smoke F1 ($w=5$)
		is that of the maps shown; COIN's values differ from the per-scene
		results behind Table~\ref{tab:yam6} by at most $0.002$ because TabPFN
		inference on the GPU is not bit-reproducible.}
	\label{fig:yam6}
\end{figure*}

Fig.~\ref{fig:yam6} shows four wildfire scenes chosen from their RGB
renderings as representative smoke plumes, with the maps of COIN and of the two
strongest baselines by mean F1 in Table~\ref{tab:yam6}, 1-NN and RF; RF is
also the most widely used of the baselines in remote-sensing classification
\cite{belgiu2016random}. COIN has the highest
smoke F1 in all four scenes, most clearly in S8 ($0.812$ against
$0.673$ and $0.508$), where both baselines miss much of the plume over land.
The 1-NN maps are the most fragmented, most visibly in S5 and S1, where
many isolated regions take the wrong class, such as the scattered smoke
between the two plumes of S1: 1-NN copies the class of the single most
similar labeled region, so one atypical seed mislabels regions across the
scene, whereas COIN predicts from all labeled regions together and gives
the most coherent maps.
All methods label much land west of the S5 extent as smoke; its
blue-to-near-infrared ratio (median $0.45$) is close to that of the smoke
inside the extent ($0.48$), not to that of the background ($0.37$), so part of it may
be faint haze the extent omits, or bright dry fields, which the reference
cannot separate. Superpixels also give blocky boundaries. Classes without seeds in a
scene (for example cloud in S1 and S8) cannot be predicted there.

\subsection{Vegetation Mapping With Simulated Labels}
\label{sec:design}

This study answers RQ2 and RQ3 on a vegetation benchmark with dense reference
masks, from which labeled regions are simulated.

\subsubsection{Biodiversity Data}

\begin{figure*}[!t]
	\centering
	\includegraphics[width=\textwidth]{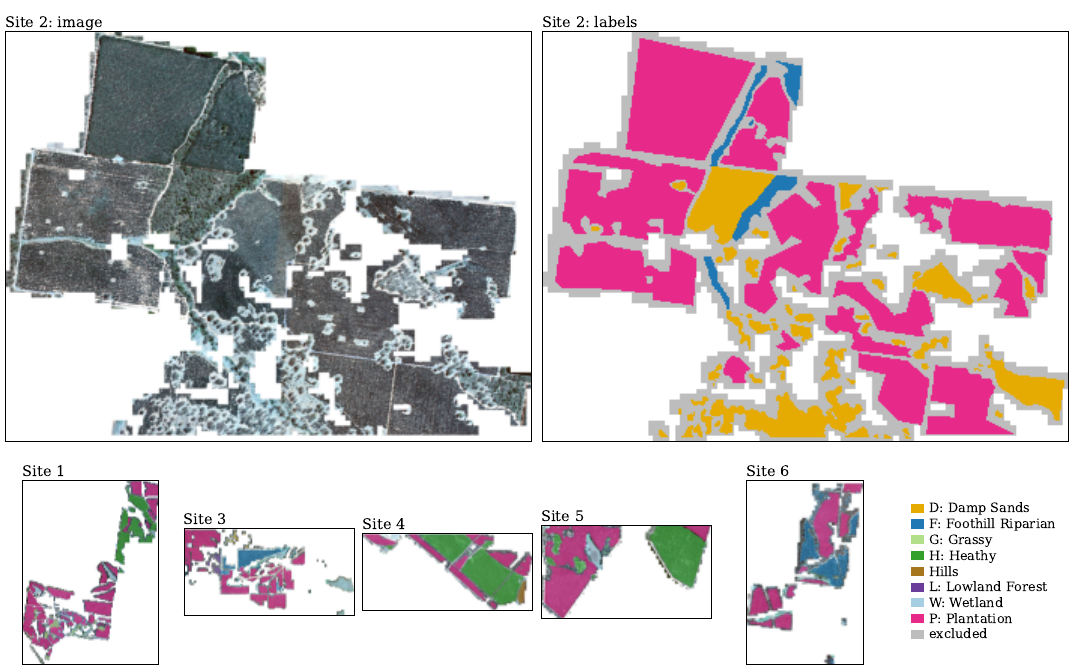}
	\caption{The six Biodiversity sites over all of their tiles, at 1.6-m
		display resolution. Site~2 is shown as true-color imagery and
		vegetation labels side by side; the other sites show the labels over
		the imagery. Gray: pixels of none of the eight classes, excluded from
		labels and evaluation. Letters as in Table~\ref{tab:sites}.}
	\label{fig:bio-overview}
\end{figure*}

Biodiversity consists of four-band aerial imagery (blue, green, red and
near-infrared) of six sites, from the VicMap 2024 mosaic, with vegetation
labels drawn as polygons and rasterized to the 0.2-m image grid
(EPSG:7854; Fig.~\ref{fig:bio-overview}).

For processing, the six site images are cut into tiles of $256\times256$
pixels (about $51\times51$~m), which are split by spatial blocks, with a
buffer between them, into 13,307 training tiles and a \emph{test set} of
1,889 tiles, of which the 1,867 with valid labels are scored.

The labels distinguish eight vegetation classes: Damp Sands Woodlands,
Foothill Riparian, Grassy Woodlands, Heathy Woodlands, Hills Woodland,
Lowland Forest, Wetland Herblands and Plantation. Pixels that belong to none
of these classes, such as tracks and bare ground, are excluded from both the
labels and the evaluation. The six sites are spatially separate, and each
contains only two to five of the eight classes (Table~\ref{tab:sites}).

\begin{table}[t]
\centering
\caption{Biodiversity sites. Support tiles: 5\% of the site's training tiles,
from which labeled regions are drawn. Test classes: share of valid test
pixels. D = Damp Sands Woodlands; F = Foothill Riparian; G = Grassy
Woodlands; H = Heathy Woodlands; L = Lowland Forest; W = Wetland Herblands;
P = Plantation.}
\label{tab:sites}
\footnotesize
\setlength{\tabcolsep}{3pt}
\begin{tabular}{@{}crrrl@{}}
\toprule
Site & Training & Support & Test & Test classes (\%) \\
\midrule
1 & 5,080 & 254 & 920 & G 2, H 43, W 11, P 43 \\
2 & 3,039 & 152 & 287 & D 10, F 13, P 76 \\
3 & 2,873 & 144 & 197 & L 0.5, W 3, P 97 \\
4 & 1,287 & 64 & 80 & H 11, P 89 \\
5 & 624 & 31 & 269 & H 16, W 7, P 77 \\
6 & 404 & 20 & 114 & F 5, P 96 \\
\bottomrule
\end{tabular}
\end{table}

\subsubsection{Per-Site Protocol}
\label{sec:design-budget}

Following the setting COIN is designed for (Section~\ref{sec:intro}), every
site is mapped
as its own image: the labeled regions of a site come only from that site, and
the resulting map is scored only on that site's test tiles.

Within each site, the labeled regions are simulated from the dense masks.
Biodiversity has no regions drawn by an analyst, and simulation lets the
number of labeled regions be varied and each setting be repeated, while the
dense masks score the complete map; labels actually drawn by analysts are
tested on the smoke scenes (Section~\ref{sec:yam6}). The labeling budget $B$
is the number of labeled regions. For each site and each of three draws, 5\%
of the site's training tiles form a reservoir of candidate regions, spread
over the site. Each candidate is labeled by majority vote over the dense mask,
and candidates without enough image data are dropped
(Section~\ref{sec:method-inference}). From this reservoir, $B$ regions are selected with class quotas
$q_c\propto n_c^\alpha$ and uniform sampling within each class
(Section~\ref{sec:method-alloc}); only these regions count as labeled, and
when the reservoir holds fewer than $B$ regions, all of them are used.
Simulated region labels inherit the accuracy of the dense masks and do not
measure annotation time.

The experiments vary different parts of this protocol:
\begin{itemize}
\item \emph{Method comparison} (Section~\ref{sec:results-main}): COIN and
every baseline receive the same labeled regions, with $B\in\{100, 250,
1000\}$ and square-root quotas ($\alpha=0.5$, COIN's default).
COIN is also run with 500 and 2000 regions, and a robustness check repeats
the comparison for $B\in\{250, 1000\}$ with the reservoir restricted to
class interiors.
\item \emph{Ablations} (Section~\ref{sec:results-context}): one component
of COIN's default is changed at a time (class quotas, within-class
selection, descriptor) with $B\in\{250, 1000\}$.
\end{itemize}

\subsubsection{Metrics}

Region predictions are expanded to pixels and scored only at valid
ground-truth locations. The primary metric is present-class pixel mIoU,
averaged over classes with ground-truth pixels in the evaluated site.
Absent classes are excluded from present-class averages, and a class
present in a site's test tiles but absent from its labeled regions scores
zero for every method. For each site, scores are averaged over the three
draws; we report the mean over the six sites and the number of sites in
which COIN is more accurate than each baseline, with a paired Wilcoxon
signed-rank test over sites (with six sites, the smallest attainable
two-sided $p$ is $0.031$). Unless stated otherwise, results are on the test set.

\subsubsection{RQ2: How Does COIN's Accuracy, Relative to the Baselines, Change With the Number of Labeled Regions?}
\label{sec:results-main}

\begin{figure*}[!t]
	\centering
	\begin{minipage}[c]{0.49\textwidth}
		\centering
		\includegraphics[width=\linewidth]{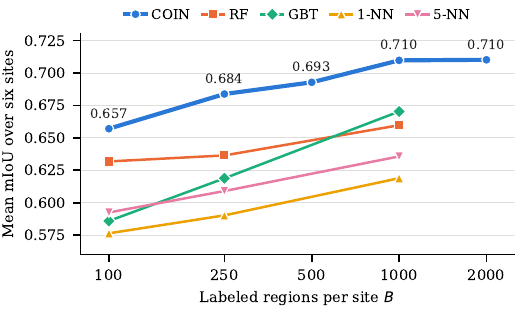}\\
		\footnotesize (a)
	\end{minipage}\hfill
	\begin{minipage}[c]{0.47\textwidth}
		\centering
		\footnotesize
		\setlength{\tabcolsep}{4pt}
		\begin{tabular}{@{}cccccc@{}}
			\toprule
			Site & COIN & RF & GBT & 1-NN & 5-NN \\
			\midrule
			1 & \textbf{0.685} & 0.634 & 0.650 & 0.563 & 0.592 \\
			2 & \textbf{0.482} & 0.457 & 0.453 & 0.448 & 0.448 \\
			3 & \textbf{0.632} & 0.543 & 0.535 & 0.475 & 0.497 \\
			4 & \textbf{0.981} & 0.957 & 0.973 & 0.887 & 0.912 \\
			5 & \textbf{0.695} & 0.636 & 0.646 & 0.598 & 0.603 \\
			6 & \textbf{0.783} & 0.732 & 0.764 & 0.744 & 0.762 \\
			\bottomrule
		\end{tabular}\\[4pt]
		(b)
	\end{minipage}
	\caption{Present-class pixel mIoU on the Biodiversity test set; all methods
		use the same labeled regions. (a) Mean over six sites against the number
		$B$ of labeled regions per site; COIN is also shown with 500 and 2000
		regions (with 2000, the context cap is raised to 2000). (b) Per site with $B=1000$ (all regions
		of the reservoir in Site~6). Per-site values are means over three
		draws.}
	\label{fig:budget}
\end{figure*}

Fig.~\ref{fig:budget}(a) compares methods that receive exactly the same labeled
regions and the same descriptors. With 250 or 1000 labeled regions per site,
COIN is the most accurate method in all six sites against every baseline
(paired Wilcoxon signed-rank test over sites, $p=0.031$, the smallest
attainable with six sites). With 1000 regions it reaches $0.710$, against
$0.660$ for RF, $0.670$ for GBT, and $0.619$
and $0.636$ for 1-NN and 5-NN\@. With 100 regions per site COIN still has the
highest mean ($0.657$ against at most $0.632$), but it is less accurate than
RF in two of the six sites and the differences are not
significant ($p\ge 0.09$). COIN's mean improves steadily with the budget
($0.657$, $0.684$ and $0.710$), as does that of every baseline. COIN alone
was also run with 500 and 2000 labeled regions, with the context cap raised
to 2000 for the latter (Fig.~\ref{fig:budget}(a)): it reaches $0.693$ with
500 and does not improve beyond 1000 ($0.710$ with 2000), so the default cap
of $K=1000$ context regions loses nothing here.

Fig.~\ref{fig:budget}(b) shows that the sites differ far more from each other
than the methods do. Site~4, dominated by Plantation and Heathy Woodlands, is
mapped almost perfectly by every method ($0.89$--$0.98$), whereas Site~2,
where Damp Sands Woodlands and Foothill Riparian are mixed into Plantation,
stays below $0.49$ for every method. COIN's largest gains are in Sites 1, 3
and 5, which contain three or four classes including small woodland or
wetland classes. In Site~6 the reservoir held only 541--771 regions, so the
1000-region setting used all of them.

Per-class F1 explains most of these differences between sites. With 1000
labeled regions, COIN maps Plantation with F1 of $0.92$--$0.996$ in every
site and Heathy Woodlands with $0.80$--$0.99$. The difficult classes are small
woodland classes mixed into larger ones: Foothill Riparian reaches only
$0.22$ in Site~2 (against $0.74$ in Site~6), Grassy Woodlands $0.36$ in
Site~1, and Damp Sands Woodlands $0.54$ in Site~2. Lowland Forest, which
covers 0.5\% of the test pixels of Site~3, is not recognized by any method
(F1 at most $0.018$), and Hills Woodland has no test pixels. COIN's
advantage comes mostly from these minority classes: for example, it reaches
$0.955$ on Wetland Herblands in Site~3 against $0.79$--$0.80$ for the
tree ensembles, and $0.36$ against at most $0.29$ on Grassy Woodlands in Site~1.

Because each region receives a single label, regions that straddle a class
boundary limit the attainable accuracy. To measure this limit, we assign every
evaluated region the majority reference class of its pixels. This oracle
reaches an mIoU of at least $0.994$ in every site, because the vegetation
reference polygons are much larger than the regions. The segmentation therefore
accounts for almost none of COIN's error; the remaining errors come from whole
regions assigned to the wrong class, mostly regions of a minority woodland
class assigned to a spectrally similar class.

\emph{Interior-only labeled regions.} Analysts tend to label the interior of
a class. Restricting the reservoir to regions at least 2~m from any change of
the reference label, which removed about a fifth of the regions, lowered
COIN by $0.017$ and $0.023$ with 250 and 1000 regions and the tree ensembles
by similar amounts ($0.006$--$0.023$). COIN remained the most accurate
method, in all six sites with 1000 regions ($p=0.031$) and in five with 250.

\subsubsection{RQ3: How Much Does Each Design Choice of COIN Contribute to Its Accuracy?}
\label{sec:results-context}

\begin{figure*}[!t]
	\centering
	\includegraphics[width=\textwidth]{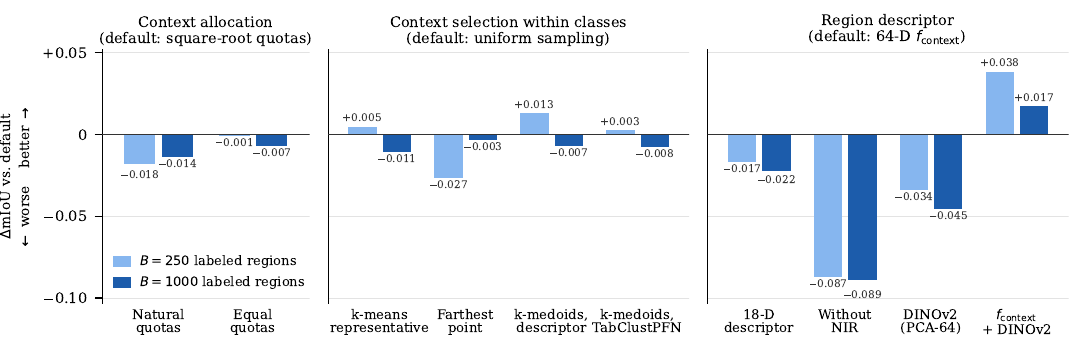}
	\caption{Change in COIN's present-class mIoU on the Biodiversity test set
		when one component of its default is changed, with $B=250$ and
		$B=1000$ labeled regions per site (mean over six sites of the per-site
		mean over three draws). Each panel names the default it is compared
		to: how the context is allocated to classes, how regions are selected
		within a class, and the region descriptor. The default reaches $0.684$
		with $B=250$ and $0.710$ with $B=1000$.}
	\label{fig:ablation}
\end{figure*}

Fig.~\ref{fig:ablation} changes one component of COIN's default at a time,
under the same per-site protocol and test set as Fig.~\ref{fig:budget}, and
reports the change in mIoU with 250 and 1000 labeled regions per site.

\emph{Context construction.} How the context is filled matters little.
Square-root quotas have the highest mean at both budgets, but natural and
equal quotas are within $0.018$ of them and neither is worse in every site.
Within the quotas, replacing uniform sampling with k-means representatives,
farthest-point sampling or k-medoids in descriptor space or in the
embedding of a frozen TabClustPFN encoder, as in LUCoS
\cite{ipas2026lucos,zhao2026tabclustpfn}, changes the mean by $-0.027$ to
$+0.013$; every selector is slightly below uniform sampling with 1000
regions.

\emph{Descriptor.} The descriptor matters more. Reducing it to its first 18
features lowers COIN by $0.017$ and $0.022$. Removing the near-infrared band
and the features derived from it lowers COIN by $0.087$ and $0.089$, most in
Site~4 (by $0.31$--$0.33$); the tree ensembles lose similar amounts
($0.079$--$0.094$) and the nearest-neighbor classifiers more
($0.114$--$0.141$). Frozen DINOv2 features of the true-color image
\cite{oquab2024dinov2}, reduced to 64 dimensions on the labeled regions of
the site, are less accurate than the generic descriptor ($-0.034$ and
$-0.045$), but appended to it they raise COIN by $0.038$ and $0.017$, in
five and four of the six sites. Because the descriptor is an exchangeable
module (Section~\ref{sec:method-features}), such features can be added
without changing the rest of COIN.

\subsection{Computational Cost}
\label{sec:results-cost}

COIN trains no network; its cost is building the context and one TabPFN
prediction over the query regions. On a YAM6 scene, predicting all 4096
regions took 1--16~s, a small part of the time needed to read and segment
the $2048\times2048$ hyperspectral cube. On Biodiversity, building the
support pool and the context took about 32~s per support draw for
the 665 support tiles of all six sites together from cached region
descriptors, and prediction took about 0.15~s per $256\times256$ tile with a
1000-region context. The archived timings did not record the GPU model, so
these figures indicate orders of magnitude rather than a matched
benchmark.

\section{Discussion}
\label{sec:discussion}

\subsection{When to Use COIN}
COIN is designed for mapping one image or area from a few labeled regions
drawn within it, and the results support it in that setting. On the twelve
YAM6 scenes, each mapped from the seed regions an analyst drew in it, COIN
had the highest mean smoke F1, the highest F1 in ten of them, and a higher F1
than each baseline in 11 or 12 of them (Table~\ref{tab:yam6}). The controlled study on Biodiversity, where
each site was mapped from its own simulated labeled regions, showed the same
ranking: COIN was more accurate than every classifier trained on the same
regions in all six sites with 250 or 1000 regions per site
(Fig.~\ref{fig:budget}). The advantage is smallest at the low end: with 100
regions per site COIN had the highest mean but was not consistently better
than RF.

COIN's advantage did not depend on the trees being starved of labels. When
RF and GBT, the strongest baselines with
250 or more regions (Fig.~\ref{fig:budget}), were trained on every labeled
region of a site's support tiles, while COIN kept its 1000-region context,
COIN still had the higher mean at 5\%, 10\% and 20\% of the training tiles
($0.710$, $0.721$ and $0.741$ against at most $0.674$, $0.698$ and $0.728$),
although the trees then used up to about 44 times as many labeled regions
in the largest site. The margin narrows as the trees receive more labels,
and at 20\% the trees were more accurate in two of the six sites, so with
abundant labels the choice of classifier matters little. When dense masks
for a substantial part of the area are available, a supervised segmentation
network trained on them is the natural choice; COIN targets the opposite
case, where only a few regions per class can be labeled.

COIN assumes that the labeled regions represent the area to be mapped. In
our experiments the labeled regions of a site came from support tiles spread
over that site, and the YAM6 seeds were spread over each scene. Transferring
labels from a few small areas to a much larger region is a different task,
which we do not address.

\subsection{Why the Classifier Matters}
The gain from TabPFN over tree ensembles trained on the same regions is
consistent on Biodiversity and large on the YAM6 scenes.
On Biodiversity the gain was largest in the sites with small woodland and
wetland classes (Section~\ref{sec:results-main}). We read this pattern as
follows. TabPFN's prior favors smooth decision functions that generalize from
few examples; it helps most when the descriptors are informative but the
labeled regions of some classes are too few for a tree ensemble to estimate
class boundaries reliably. No classifier can compensate for a class that is
missing from the labeled regions.

Descriptors matter more than how the context is filled
(Section~\ref{sec:results-context}). The near-infrared band mattered to every
method: removing it lowered COIN, the tree ensembles and the
nearest-neighbor classifiers by $0.08$--$0.14$. RGB foundation model
features did not replace the multispectral descriptor, but appended to it
they raised COIN by $0.017$--$0.038$, so combining foundation features with
domain descriptors is a promising extension. Descriptor modules should be
fixed from domain knowledge or the labeled regions alone and then validated,
not assumed to help.

\subsection{Context Construction}
How the context is filled mattered less than which classifier uses it. With
only two to five classes per site, natural, square-root and equal class
quotas differed by less than $0.02$ on the test set, with square-root
allocation highest on average. Representation-based selectors, including a latent-medoid selector in the spirit of
LUCoS~\cite{ipas2026lucos}, did not consistently beat uniform sampling
within quotas.
These negative results suggest that simple stratified random sampling is a
sound default, and that an analyst's time is better spent covering every
class in the area than hand-picking typical examples within a class.
Labeling only class interiors, as analysts tend to, cost every method at
most $0.023$ and left COIN's advantage intact, so labels need not be placed near
class boundaries.

\subsection{Limitations}

The evaluation covers twelve smoke scenes and six vegetation sites; the
smoke references are analyst delineations with uncertain faint margins, and
the vegetation region labels are simulated from dense masks, so a broader
evaluation with more analysts and scenes would strengthen the conclusions.
Because each region receives a single label, COIN's maps follow the
superpixel boundaries, which matters more for diffuse targets such as smoke
than for the vegetation classes. Finally, the baselines use default or
original-pipeline settings and, like COIN, are not tuned per dataset.

\section{Conclusion}
\label{sec:conclusion}
We studied mapping a scene from a few labeled regions as region-level
tabular in-context learning. COIN describes superpixels with a compact region
descriptor and labels every remaining region with a frozen TabPFN, using the
labeled regions as its context, without training a network. On twelve
hyperspectral smoke scenes, each mapped from the seed regions an analyst drew
in it, it reached a mean smoke F1 of $0.707$ against at most $0.634$ for
classifiers trained on the same seeds. In a controlled study on six
vegetation sites, with region labels simulated from dense masks, it reached
a mean present-class mIoU of $0.710$ with 1000 labeled regions per site on
test tiles from separate spatial blocks, against at most
$0.670$, and it was the most accurate method in every site. Tree ensembles
given every region of the labeled tiles, up to about 44 times more, narrowed
but did not close the gap on average. The descriptor mattered most:
removing the near-infrared band lowered every method by $0.08$--$0.14$. How
the context is filled mattered little: class quotas changed COIN by less than
$0.02$, and representation-based example selection did not consistently
help.
COIN is therefore best
used to turn a few confident region labels, spread over the image to be
mapped, into a dense map without training a network. Future work should let the propagation step exploit
larger label pools, through context ensembles or retrieval, combine the
generic descriptor with features from foundation models, which raised
accuracy in our ablations, and evaluate COIN on more scenes labeled by
analysts.

\section*{Code and Data Availability}
The code repository for COIN is \url{https://github.com/ShaLu-ML/COIN}.
The imagery and annotations used in this study are not distributed through
the code repository. Access to the data is available upon request to the
corresponding author, subject to the applicable data-provider permissions
and sharing agreements.

\bibliographystyle{IEEEtran}
\bibliography{references,drafts/related_work_new_refs,drafts/fire_burn_refs}
\end{document}